\documentclass[10pt,twocolumn,letterpaper]{article}
\PassOptionsToPackage{table}{xcolor}
\usepackage[pagenumbers]{cvpr}
\usepackage{microtype}
\usepackage{multirow}
\usepackage{arydshln}
\definecolor{rankfirst}{RGB}{254,215,215}
\definecolor{ranksecond}{RGB}{255,235,204}
\definecolor{rankthird}{RGB}{255,248,184}

\newcommand{\first}[1]{\cellcolor{rankfirst}#1}
\newcommand{\second}[1]{\cellcolor{ranksecond}#1}
\newcommand{\third}[1]{\cellcolor{rankthird}#1}

\definecolor{cvprblue}{rgb}{0.21,0.49,0.74}
\usepackage[breaklinks,colorlinks,allcolors=cvprblue]{hyperref}
\hypersetup{
  pdftitle={ReSegMap: Online Zero-Shot 3D Instance Segmentation with Continual Correction in Evolving Scenes},
  pdfauthor={Bo Feng, Xinyang Zhu, Yuanyang Zhang, Jianbo Mei, Li Yao}
}

\title{ReSegMap: Online Zero-Shot 3D Instance Segmentation with Continual Correction in Evolving Scenes}
\author{Bo Feng\quad Xinyang Zhu\quad Yuanyang Zhang\quad Jianbo Mei\quad Li Yao\thanks{Corresponding author.}\\[0.3em]
{\normalsize School of Computer Science and Engineering, Southeast University, Nanjing, China}
}

\begin{document}
\maketitle

\begin{figure*}[t]
    \centering
    \includegraphics[width=\textwidth]{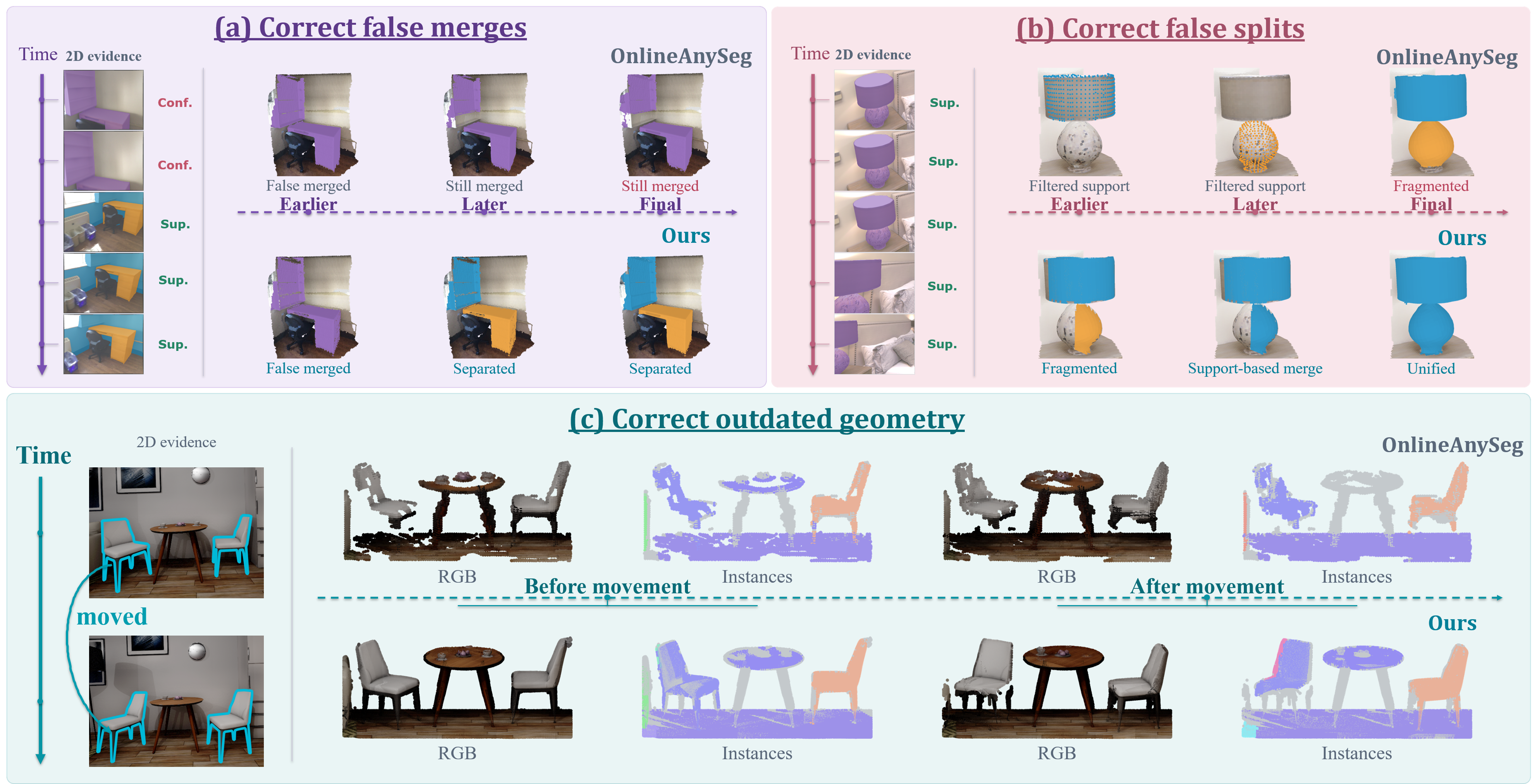}
    \caption{\textbf{Motivation of ReSegMap.}
    Online 3D instance segmentation requires continual correction
    to address three types of errors: (a) correcting false merges,
    where distinct objects are incorrectly grouped, using conflict
    evidence; (b) correcting false splits, where complementary
    parts of the same object remain disconnected, using support
    evidence; and (c) correcting outdated geometry after object
    motion by removing obsolete surfaces and updating the instance
    map. Conf. and Sup. denote conflict and support evidence,
    respectively. Comparisons with OnlineAnySeg illustrate the
    importance of continually correcting both instance structures
    and scene geometry.}
    \label{fig:teaser}
\end{figure*}

\begin{abstract}
Online zero-shot 3D instance segmentation enables embodied agents to build instance maps from RGB-D streams without category-specific 3D training. However, existing methods mainly accumulate observations, allowing errors from noisy or incomplete 2D masks to persist and propagate as incorrect instance associations and fragmented or mixed regions. They also leave outdated geometry when objects change outside the camera's field of view. Therefore, we present \textbf{ReSegMap}, an online zero-shot framework that continually corrects instance structures and scene geometry. ReSegMap combines an explicit surfel representation with a revisable region-association graph. Its multi-observation temporal correction uses confidence-weighted mask evidence to associate complementary object parts, minimum-cut optimization to correct erroneous associations, and region partitioning to resolve mixed regions. Its change-aware map correction uses depth evidence to remove outdated surfels and update affected instances. Experiments on static and changing-scene datasets demonstrate that ReSegMap outperforms existing methods while maintaining up-to-date 3D instance maps.
\end{abstract}
    
\section{Introduction}
\label{sec:introduction}

3D instance segmentation is fundamental to object-level scene understanding and embodied applications such as robotic exploration, navigation, and manipulation~\cite{grinvald2019volumetric, kim2024ovmap, laina2026findanything}. Offline methods \cite{takmaz2023openmask3d, nguyen2024open3dis, zhao2025sam2object} typically rely on pre-reconstructed geometry and multi-view observations, limiting their applicability to agents exploring unseen environments. Online 3D instance segmentation instead builds scene geometry and identifies instances from sequential RGB-D observations. Recent 2D segmentation foundation models \cite{cheng2022masked,kirillov2023segment,ravi2025sam,carion2026sam} further enable zero-shot 3D segmentation by lifting and associating 2D masks across views \cite{yang2023sam3d, tang2025onlineanyseg, xu2026stream3d}, without task-specific 3D instance training.

Despite this progress, existing methods mainly emphasize \emph{accumulation rather than correction}. Noisy or incomplete 2D masks can merge distinct objects or fragment a single object, and subsequent observations are often fused into existing instance assignments without adequately reassessing historical regions using cross-view agreement and disagreement. Such errors therefore persist and propagate over time. In addition, objects may move or disappear outside the camera's field of view, leaving outdated geometry and instance associations in the map. These two problems are coupled: incorrect associations assign surfaces to the wrong instances, while obsolete geometry can mislead later association. Addressing them requires an online system that can revise both historical instance relationships and reconstructed geometry using new visual and geometric evidence.

Therefore, we present \textbf{ReSegMap}, an online zero-shot 3D instance segmentation framework for continual correction of instance structures and scene geometry. ReSegMap uses an explicit surfel-based reconstruction backbone \cite{pfister2000surfels, schops2019surfelmeshing, whelan2015elasticfusion}. Unlike a conventional single-volume TSDF \cite{newcombe2011kinectfusion, niessner2013voxel}, which fuses measurements into voxel-wise signed-distance estimates, surfels represent individually addressable surface elements and thus facilitate selective geometry updates and removal while accommodating thin structures and varying observation resolutions. We organize surfels into persistent spatial regions and connect them with a revisable region association graph, whose connected components define object instances. This decouples editable surface geometry from instance-level associations.

ReSegMap first performs geometry-guided instance merging using geometric and visual cues. It then applies two complementary correction mechanisms. \emph{Multi-observation temporal correction} accumulates confidence-weighted support and conflict evidence from multi-view 2D masks. Support establishes missing associations between complementary object parts, whereas conflict triggers confidence-weighted minimum cuts \cite{boykov2004experimental} to separate erroneously grouped regions. Multi-observation verification further partitions regions containing mixed object parts. \emph{Change-aware map correction} compares incoming depth observations with reconstructed surfaces, accumulates surfel validity confidence, and removes outdated geometry with instance-aware updates.

Our main contributions are summarized as follows:
\begin{itemize}
    \item We present a \textbf{revisable surfel-based framework for online zero-shot 3D instance segmentation}, integrating editable geometry, geometry-guided merging, and a revisable region association graph and change-aware geometry correction for continual instance-map maintenance.
    \item We propose a \textbf{multi-observation temporal correction mechanism} that uses visibility-aware support and conflict evidence to establish missing associations, remove erroneous connections through confidence-weighted graph cuts, and refine mixed regions.
    \item Experiments on \textbf{static and changing-scene datasets} demonstrate that ReSegMap \textbf{outperforms existing methods} in online zero-shot 3D instance segmentation while effectively correcting outdated geometry.
\end{itemize}

\section{Related Work}
\label{sec:related_work}

\subsection{Supervised 3D Instance Segmentation}
Supervised 3D instance segmentation has evolved from point grouping and proposal aggregation toward query-based mask prediction. Early methods group points using geometric and semantic cues or aggregate object proposals, with subsequent approaches improving grouping robustness through soft semantic assignments \cite{jiang2020pointgroup,engelmann20203d,vu2022softgroup}. Transformer-based methods further adopt learnable instance queries for direct mask prediction over point-based and superpoint-based representations \cite{schult2023mask3d,sun2023superpoint,kolodiazhnyi2024oneformer3d}. This paradigm has also extended to online RGB-D perception by integrating 2D foundation-model masks with trainable 3D-aware queries for incremental instance prediction \cite{xu2025embodiedsam}. However, these methods generally require costly 3D instance annotations and task-specific training, motivating zero-shot alternatives that leverage pretrained visual priors to generalize to unseen scenes.

\subsection{Zero-Shot 3D Instance Segmentation}
Visual foundation models (VFMs), particularly SAM \cite{kirillov2023segment} and SAM~2 \cite{ravi2025sam}, provide generalizable 2D masks that facilitate zero-shot 3D instance segmentation. Early approaches lift and aggregate multi-view 2D masks into 3D instances, with subsequent methods incorporating geometric primitives, hierarchical region growing, and complementary 3D priors to improve instance consistency \cite{yang2023sam3d,yin2024sai3d,yang2024sa3dip}. To further improve cross-view consistency, later approaches explore multi-view mask consensus, 3D prompt alignment, and video-based mask tracking \cite{yan2024maskclustering,xu2025sampro3d,zhao2025sam2object,nguyen2025any3dis}, while others exploit 3D-guided mask matching and geometric association \cite{zhao2026mv3dis,he2025pointseg}. Despite these advances, most methods operate offline and rely on pre-reconstructed geometry and multi-view observations, limiting their applicability to online settings with incremental RGB-D inputs.

\subsection{Online 3D Instance Segmentation}
Online 3D instance segmentation incrementally processes RGB-D observations while maintaining object instances across views. Early methods integrate per-frame predictions into persistent volumetric maps \cite{narita2019panopticfusion}. Recent VFM-based approaches introduce geometric-semantic mask merging or 3D-aware queries for online instance prediction \cite{tang2025onlineanyseg,xu2025embodiedsam}, while subsequent work explores temporal instance consistency and fragment-to-instance assembly \cite{wang2026online,wang2026samosaic3d}. Other approaches extend online segmentation to monocular observations and Gaussian mapping, as demonstrated by MoonSeg3R \cite{du2026moonseg3r} and OnlinePG \cite{zhai2026onlinepg}. Stream3D \cite{xu2026stream3d} further improves streaming consistency through multi-view noise-mask filtering and manifold refinement.

Despite these advances, existing methods primarily focus on incremental instance construction and cross-view association, with limited mechanisms for explicitly revising previously established instance structures. In contrast, ReSegMap exploits confidence-weighted multi-view mask evidence to establish missing associations, correct erroneous groupings, refine mixed regions, and remove outdated geometry under scene changes.

\section{Method}
\label{sec:method}

Given a sequence of RGB-D observations
\(\mathcal{O}_t=(I_t,D_t,\mathbf{T}_t,\mathbf{K})\),
where \(I_t\in\mathbb{R}^{H\times W\times 3}\) and
\(D_t\in\mathbb{R}^{H\times W}\) denote aligned color and depth
images, \(\mathbf{T}_t\in\mathbb{R}^{4\times 4}\) is the
camera-to-world transformation matrix, and
\(\mathbf{K}\in\mathbb{R}^{3\times 3}\) is the camera intrinsic
matrix, our goal is to incrementally reconstruct a scene and
maintain its 3D instance segmentation while correcting previous
instance assignments and outdated geometry as new observations
arrive.

\subsection{Overview}
\label{sec:overview}

\begin{figure*}[t]
    \centering
    \includegraphics[width=\textwidth]{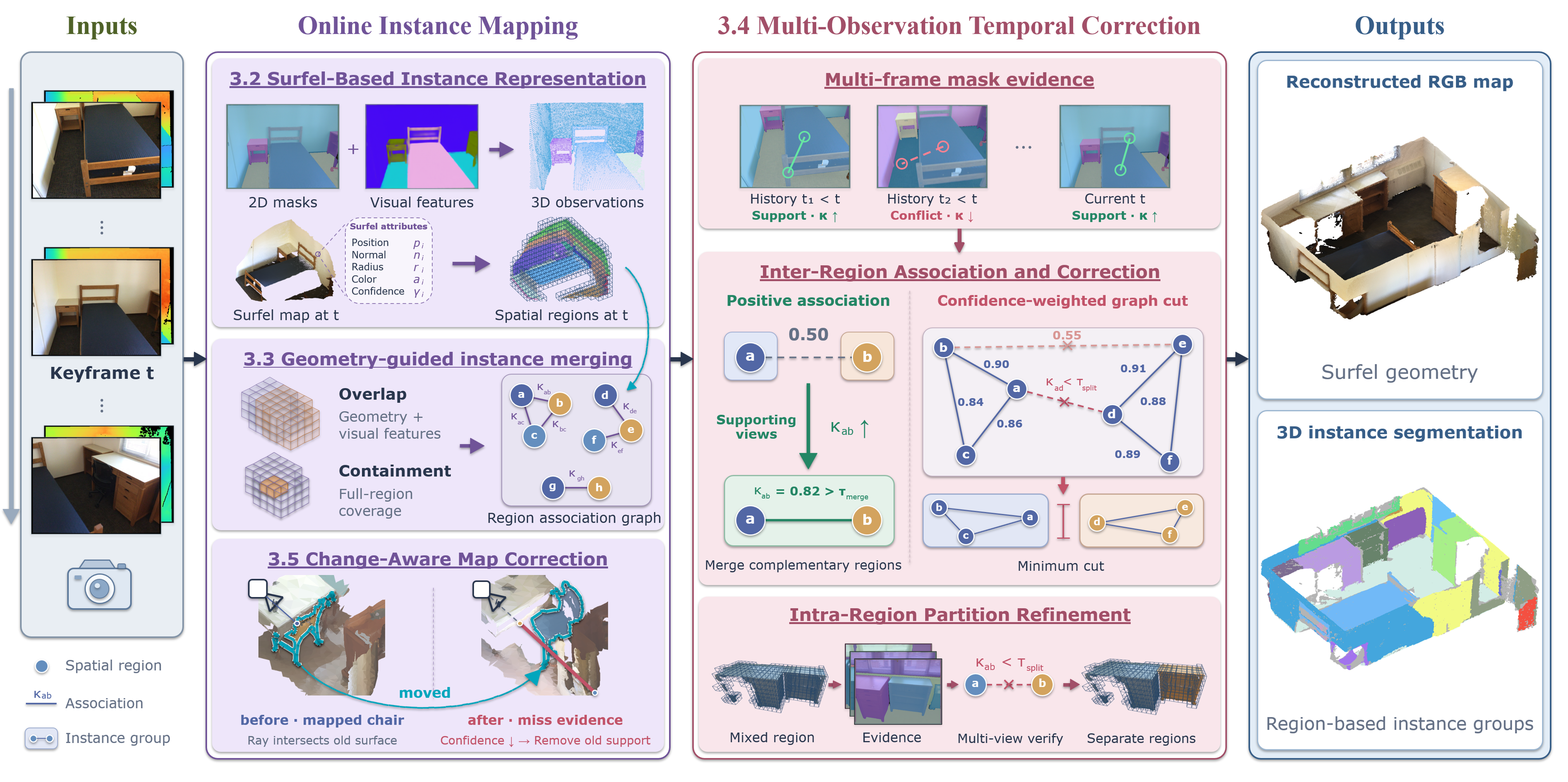}
    \caption{\textbf{Overview of ReSegMap.} Given an RGB-D stream,
    ReSegMap performs online 3D instance segmentation through four
    components: (a) surfel-based representation, organizing
    reconstructed geometry into persistent regions; (b) geometry-guided
    instance merging via overlap and containment;
    (c) temporal correction using multi-view mask evidence for
    positive association, confidence-weighted graph cuts, and
    region partitioning; and (d) change-aware map correction
    through outdated surfel removal and instance map updating.}
    \label{fig:overview}
\end{figure*}

We represent the map state at time $t$ as
$\mathcal{M}_t=(\mathcal{S}_t,\mathcal{C}_t,\mathcal{R}_t,\mathcal{G}_t)$,
where $\mathcal{S}_t$ denotes the surfel-based scene geometry,
$\mathcal{C}_t$ contains 3D observations lifted from 2D instance
masks, $\mathcal{R}_t$ comprises persistent spatial regions, and
$\mathcal{G}_t$ denotes the current instance segmentation obtained
by grouping these regions through a revisable association graph.

As illustrated in Fig.~\ref{fig:overview}, ReSegMap incrementally
reconstructs scene geometry and lifts 2D instance masks and visual
features from segmentation keyframes into persistent spatial
regions (Sec.~\ref{sec:surfel_rep}). It then establishes initial
region associations through geometry-guided merging
(Sec.~\ref{sec:online_association}), and revises instance
structures through multi-observation temporal correction,
including inter-region association and intra-region partition
refinement (Sec.~\ref{sec:temporal_correction}). Meanwhile,
change-aware map correction removes outdated surfels and updates
affected instances as new observations arrive
(Sec.~\ref{sec:map_correction}).

\subsection{Surfel-Based Instance Representation}
\label{sec:surfel_rep}

\noindent\textbf{Surfel reconstruction.}
Unlike implicit TSDF-based representations, ReSegMap adopts
an explicit surfel representation whose individually
addressable surface elements facilitate local geometry
updates and removal. We adapt SurfelMeshing
\cite{schops2019surfelmeshing} for incremental and editable
3D instance mapping. Given an RGB-D frame and its camera
calibration, valid depth measurements are back-projected
into the world coordinate system to obtain 3D surface points.
The scene geometry $\mathcal{S}_t$ is maintained as a set of
surfels $s_i=(\mathbf{p}_i,\mathbf{n}_i,r_i,\mathbf{a}_i,\gamma_i)$,
representing position, normal, radius, color, and
reconstruction confidence, respectively. We fuse associated
measurements using observation weights while preserving
surfel identities to support selective surface updates
and removal.

\noindent\textbf{Mask-derived 3D observations.}
For each segmentation keyframe, a frozen 2D segmentation
model \cite{cheng2022masked} predicts instance masks
$\{M_j\}$, while a frozen LSeg model \cite{li2022language}
extracts dense visual features $\mathbf{F}_t$. Each mask
descriptor $\mathbf{f}_j$ is obtained by normalizing the
pixel-wise features, average pooling them within the mask,
and normalizing the pooled feature. We associate each 2D
mask with the reconstructed surfels to form a 3D observation
$c_j=(\mathcal{U}_j,\mathcal{V}_j,\mathbf{f}_j)$, where
$\mathcal{U}_j$ denotes its surfel support,
$\mathcal{V}_j$ its fixed-world-voxel footprint, and
$\mathbf{f}_j$ its visual descriptor. Given voxel size $h$
and grid origin $\mathbf{o}$, we define
\begin{equation}
\nu_h(\mathbf{p})=
\left\lfloor\frac{\mathbf{p}-\mathbf{o}}{h}\right\rfloor,
\qquad
\mathcal{V}_j=
\{\nu_h(\mathbf{p}_i)\mid i\in\mathcal{U}_j\},
\label{eq:world_voxel}
\end{equation}
where $\mathbf{p}_i$ denotes the associated surfel center
at the observation time. These voxel footprints provide
spatial evidence for subsequent overlap- and
containment-based merging.

\noindent\textbf{Spatial regions and instance grouping.}
Since each observation captures only a partial,
view-dependent portion of an object, we aggregate
observations into persistent spatial regions
$\mathcal{R}_t=\{R_k\}$, each representing a spatially
coherent portion of the scene. Each region owns a set of
world-grid cells $\mathcal{V}(R_k)$, initialized from
connected, mask-consistent observations. Unlike potentially
overlapping observation footprints, distinct regions have
disjoint cell ownership, ensuring an unambiguous spatial
partition without duplicated geometric support.

We maintain an undirected region association graph
$\mathcal{H}_t=(\mathcal{R}_t,\mathcal{E}_t)$, where vertices
represent persistent regions and edges encode their
associations. The connected components define the current
instance segmentation:
\begin{equation}
\mathcal{G}_t=
\operatorname{CC}(\mathcal{H}_t)=
\{G_t^1,\ldots,G_t^{N_t}\},
\label{eq:instance_components}
\end{equation}
where each component $G_t^q\subseteq\mathcal{R}_t$
represents an object instance, whose geometric support
is the union of its constituent regions.

\subsection{Geometry-Guided Instance Merging}
\label{sec:online_association}

\begin{figure}[t]
    \centering
    \includegraphics[width=\columnwidth]{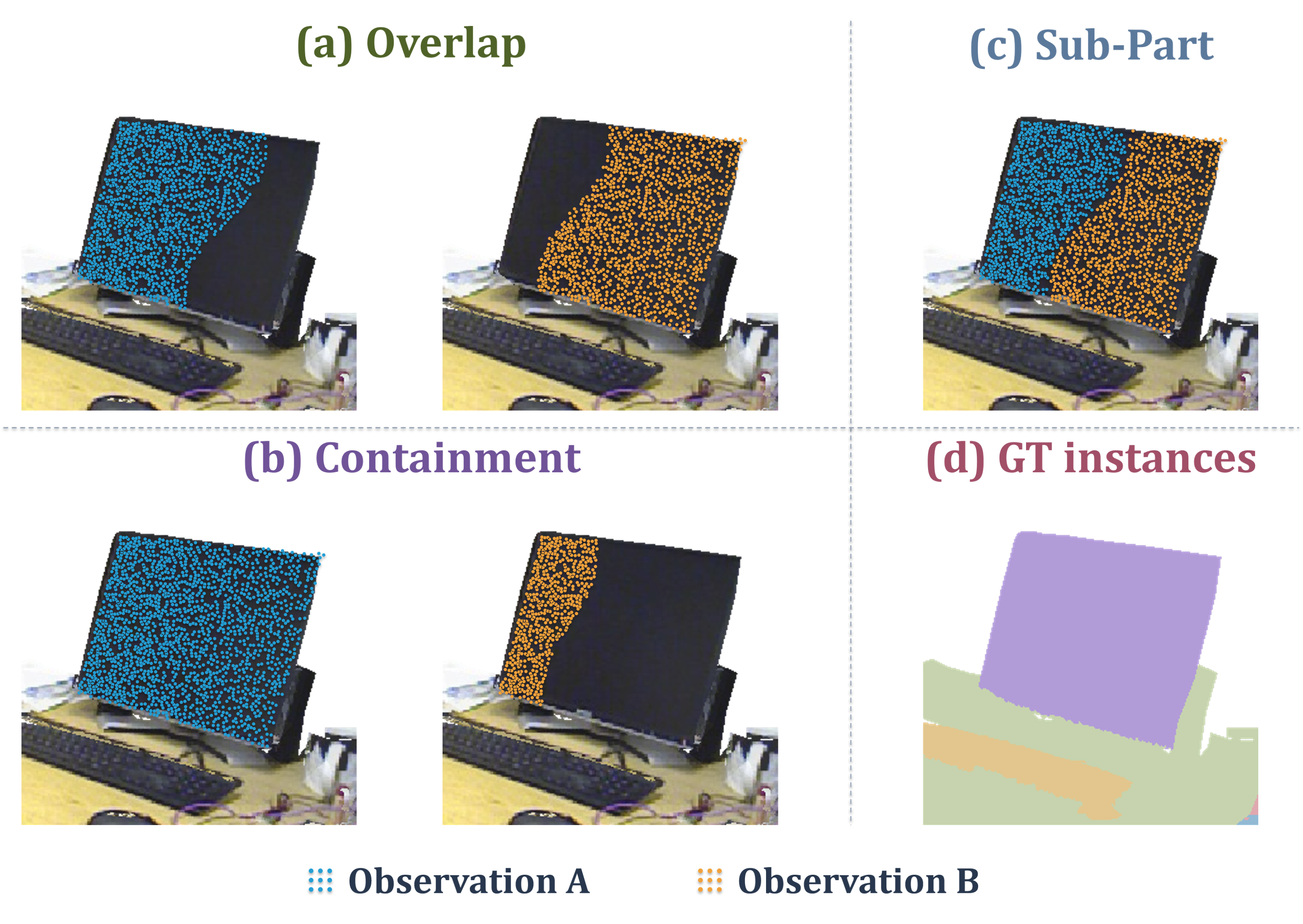}
    \caption{\textbf{Three typical spatial relationships.}
    (a) Overlap. (b) Containment. (c) Sub-Part.
    (d) GT instances.
    Blue and orange denote two observations.}
    \label{fig:merge_cases}
\end{figure}

\noindent\textbf{Three spatial relationships.}
As illustrated in Fig.~\ref{fig:merge_cases}, we consider
three spatial relationships between partial 3D observations:
\emph{Overlap}, where two observations share substantial
geometric support; \emph{Containment}, where one observation
is largely contained within another; and \emph{Sub-Part},
where complementary object parts have little or no spatial
overlap. The first two can be evaluated using geometric and
visual cues within individual frames, whereas Sub-Part
requires cross-frame association evidence
(Sec.~\ref{sec:temporal_correction}).

\noindent\textbf{Group-level merging.}
We perform merging between current instance groups
$A,B\in\mathcal{G}_t$, using their aggregated voxel footprints
$\mathcal{V}_A$ and $\mathcal{V}_B$. An accepted association
adds edges between their constituent regions in the
association graph, merging the corresponding connected
components.

\noindent\textbf{Overlap-based merging.}
Since different views may capture unequal portions of an
object, we measure overlap within their comparable observed
support. Let $\mathcal{W}_f$ denote the union of 3D-observation
voxel footprints in frame $f$, and define
$\mathcal{W}_B=\bigcup_{f\in\mathcal{F}_B}\mathcal{W}_f$,
where $\mathcal{F}_B$ contains the frames contributing
observations to group $B$. We define directional coverage as
\begin{equation}
c(A\mid B)=
\frac{|\mathcal{V}_A\cap\mathcal{V}_B|}
{|\mathcal{V}_A\cap\mathcal{W}_B|}.
\label{eq:observation_aware_coverage}
\end{equation}
Inspired by the multi-cue merging strategy of OnlineAnySeg
\cite{tang2025onlineanyseg}, we complement geometric overlap
with visual-semantic similarity from LSeg \cite{li2022language}
and local geometric similarity from FCGF \cite{choy2019fully}. The resulting
association score is
\begin{equation}
\begin{aligned}
s_{\mathrm{ov}}(A,B)
&=\frac{c(A\mid B)+c(B\mid A)}{2}\\
&\quad+s_{\mathrm{LSeg}}(A,B)+s_{\mathrm{FCGF}}(A,B),
\end{aligned}
\label{eq:overlap_association_score}
\end{equation}
where $s_{\mathrm{LSeg}}$ and $s_{\mathrm{FCGF}}$ denote
the cosine similarities of normalized LSeg and FCGF
descriptors, respectively. We accept an overlap-based
merge when $s_{\mathrm{ov}}(A,B)>\tau_{\mathrm{ov}}$.

\noindent\textbf{Containment-based merging.}
To identify a smaller group $A$ whose spatial support is
largely covered by another group $B$, we define an
asymmetric containment measure:
\begin{equation}
\rho(A\rightarrow B)=
\frac{|\mathcal{V}_A\cap\mathcal{V}_B|}
{|\mathcal{V}_A|}.
\label{eq:containment_association}
\end{equation}
Unlike bidirectional overlap, this measure evaluates the
fraction of $A$'s footprint covered by $B$. We accept a
containment-based merge when
$\rho(A\rightarrow B)>\tau_{\mathrm{con}}$ and
$s_{\mathrm{LSeg}}(A,B)>\tau_{\mathrm{sem}}$,
ensuring both spatial containment and visual-semantic
consistency.

\subsection{Multi-Observation Temporal Correction}
\label{sec:temporal_correction}

Geometric merging cannot reliably associate complementary
object parts with little or no spatial overlap, while noisy
or incomplete 2D masks may introduce erroneous inter-region
associations or mix surfaces of different objects within a
region. ReSegMap therefore accumulates confidence-weighted
support and conflict evidence from multiple observations
to correct instance structures at both inter-region and
intra-region levels.

\paragraph{Visibility-Aware Temporal Evidence.}
For each region $R_i$, we project the centers of its occupied
voxels into the 2D instance masks and depth maps of the
current and recent historical segmentation keyframes.
Visibility and depth-consistency checks exclude occluded
or unreliable projections. When valid projections are
predominantly assigned to a single 2D mask, we denote its
label by $m_i^f$; otherwise, the observation is treated as
unknown. For reliably observed region pairs, matching and
different mask labels indicate support and conflict,
respectively. We derive an evidence weight
$w_{ij}^f\in[0,1]$ from the confidence of the corresponding
2D masks, further weighting conflicting evidence by its
coverage of the current instances to suppress spurious
local fragments.

We accumulate supporting evidence $P_{ij}$ and conflicting
evidence $N_{ij}$ for each region pair:
\begin{equation}
\begin{aligned}
P_{ij}^{f} &= \lambda^{w_{ij}^{f}}P_{ij}^{f-1}
+w_{ij}^{f}\,\mathbb{I}[m_i^{f}=m_j^{f}],\\
N_{ij}^{f} &= \lambda^{w_{ij}^{f}}N_{ij}^{f-1}
+w_{ij}^{f}\,\mathbb{I}[m_i^{f}\ne m_j^{f}],
\end{aligned}
\label{eq:temporal_evidence}
\end{equation}
where $\lambda$ controls temporal decay and unknown
observations leave the accumulated evidence unchanged.
We then compute the association score
\begin{equation}
\kappa_{ij}=\frac{1+P_{ij}}{2+P_{ij}+N_{ij}},
\label{eq:temporal_association}
\end{equation}
which increases with consistent co-assignment and decreases
with conflicting observations, taking a neutral value
in the absence of evidence.

\paragraph{Inter-Region Association and Correction.}
The association score $\kappa_{ij}$ supports both positive
association and negative correction. We establish an edge
between $R_i$ and $R_j$ when
$\kappa_{ij}>\tau_{\mathrm{merge}}$. Conversely, when
$\kappa_{ij}<\tau_{\mathrm{split}}$, we impose a separation
constraint $g=(L_g,R_g)$, where $L_g$ and $R_g$ denote
two sets of regions that should be separated. This enables
both the association of complementary object parts and
the correction of erroneous historical groupings.

Since directly removing a conflicting edge may leave
alternative paths between the two region sets, we perform
a \emph{confidence-weighted minimum cut} on the affected
connected component $\mathcal{H}_g=(V_g,E_g)$. We use
$\kappa_{ij}$ as the removal cost of each existing edge,
assigning higher costs to stronger associations:
\begin{equation}
\begin{aligned}
U^{\star}=\arg\min_{U\subseteq V_g}\quad
&\sum_{(i,j)\in\delta_g(U)}\kappa_{ij},\\
\mathrm{s.t.}\quad
&L_g\subseteq U,\quad R_g\cap U=\varnothing,
\end{aligned}
\label{eq:protected_mincut}
\end{equation}
where $\delta_g(U)$ denotes the existing edges crossing
the partition. As illustrated in Fig.~\ref{fig:overview},
the resulting cut separates the conflicting region sets
by removing the minimum-cost connections while preserving
stronger associations. The connected components after
removing the cut edges define the revised instance groups.

\paragraph{Intra-Region Partition Refinement.}
Inter-region graph cuts cannot resolve under-segmentation
within a single region, particularly at mixed boundaries
containing surfaces from adjacent objects. When projections
across multiple observations reveal distinct objects
represented by sufficiently supported 2D masks, we derive
disjoint candidate sub-parts
$\mathcal{P}_i=\{P_i^1,\ldots,P_i^K\}$ within
$\mathcal{V}(R_i)$. Rather than splitting the region
immediately, we evaluate candidate part pairs using the
same visibility-aware evidence model in
Eqs.~\ref{eq:temporal_evidence}--\ref{eq:temporal_association}.
Parts supported as belonging together remain grouped,
whereas consistently conflicting parts are separated.
Once the evidence establishes a sufficiently resolved
and consistent partition, we create new persistent regions
and reassess their associations with other regions.
This enables temporal correction to refine both
inter-region connectivity and intra-region boundaries.

\subsection{Change-Aware Map Correction}
\label{sec:map_correction}

When objects move or disappear outside the camera's field of
view, their previously reconstructed surfaces may become
outdated. ReSegMap detects such changes by comparing
reconstructed surfel depths with incoming depth observations
and updates the corresponding geometry and instance maps.

\paragraph{Depth-Based Change Verification.}
For an existing surfel projected into the current view, let
$z_{i,t}(\mathbf{u})$ and $D_t(\mathbf{u})$ denote its
predicted and measured depths, respectively. We define the
depth discrepancy as
$\delta=D_t(\mathbf{u})-z_{i,t}(\mathbf{u})$,
with a fixed tolerance $\epsilon$. The change-evidence
increment is defined as
\begin{equation}
\eta_{i,t}(\mathbf{u})=
\begin{cases}
\eta_{\mathrm h}, & |\delta|\leq\epsilon,\\
-\eta_{\mathrm m}, & \delta>\epsilon,\\
0, & \text{otherwise},
\end{cases}
\label{eq:depth_change_evidence}
\end{equation}
where positive and negative increments correspond to
consistent surfaces (\emph{Hit}) and free-space contradictions
(\emph{Miss}), respectively. A closer measured surface
indicates occlusion and contributes no change evidence,
while unreliable comparisons are ignored.

The evidence updates the confidence of the corresponding
surfel as
\begin{equation}
\gamma_{i,t}=
\gamma_{i,t-1}
\exp\big(\eta_{i,t}(\mathbf{u})\big).
\label{eq:surfel_change_confidence}
\end{equation}
Repeated hits reinforce surfels, whereas misses progressively
reduce their confidence. Occluded or unobserved surfels remain
unchanged, and surfels with
$\gamma_{i,t}\leq\exp(\tau_{\mathrm{del}})$ are removed.

\paragraph{Instance-Aware Map Updating.}
Depth observations may confirm the removal of only part of
an outdated object, leaving unobserved geometry at its former
location. For each affected instance $G_t^q$, we maintain
its reference surfel support $\mathcal{B}_q$ and denote by
$\mathcal{D}_q\subseteq\mathcal{B}_q$ the surfels confirmed
as removed by direct depth evidence. We compute the removed
fraction as
$r_q^{\mathrm{del}}=|\mathcal{D}_q|/|\mathcal{B}_q|$.
When $r_q^{\mathrm{del}}>\tau_{\mathrm{inst}}$, the remaining
geometry of the outdated instance is also removed.
Finally, we remove small disconnected components and isolated
geometric remnants, and update the affected observation
evidence and region associations to maintain consistency
between the reconstructed geometry and instance segmentation.

\begin{figure}[t]
    \centering
    \includegraphics[width=\columnwidth]{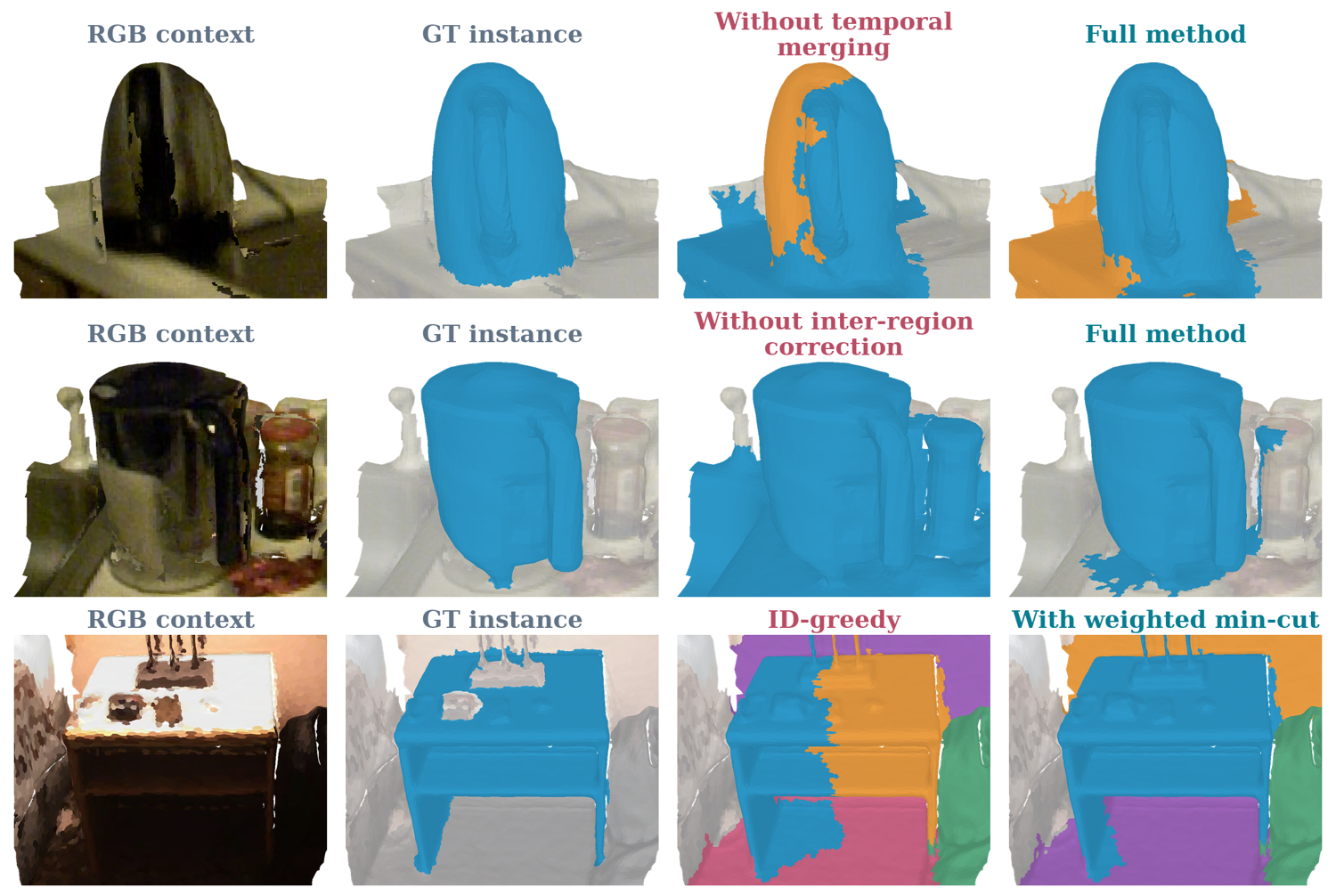}
    \caption{\textbf{Qualitative ablation results of ReSegMap.}
    From left to right: RGB context, ground-truth instance,
    ablated variant, and the corresponding result of the full
    method. The first row illustrates the effect of temporal
    supplementary merging, the second row demonstrates the
    importance of inter-region correction, and the third row
    compares ID-ordered greedy regrouping with
    confidence-weighted minimum cut.}
    \label{fig:ablation}
\end{figure}

\section{Experiments}
\label{sec:experiments}

\subsection{Experimental Settings}
\label{sec:experimental_settings}

\paragraph{Datasets.}
We evaluate ReSegMap on six indoor datasets covering static and changing scenes. Static-scene evaluation includes 10 ScanNet200 \cite{rozenberszki2022language}, 12 SceneNN \cite{hua2016scenenn}, and 8 Replica \cite{straub2019replica} scenes. Changing-scene evaluation includes one Flat \cite{schmid2022panoptic} scene, 15 3RScan \cite{wald2019rio} scene pairs, and 2 Aria \cite{pan2023aria} scenes. For changing sequences, runs before and after scene changes are concatenated into continuous RGB-D streams.

\paragraph{Evaluation Metrics.}
We evaluate 3D instance segmentation using AP, AP$_{50}$, and AP$_{25}$, following previous works \cite{yang2023sam3d,tang2025onlineanyseg,xu2026stream3d}. Predicted instances are projected onto ground-truth point clouds for evaluation. For changing scenes, we additionally report Preservation Rate (PR) and Rejection Rate (RR) \cite{lim2021erasor}, measuring the preservation of unchanged geometry and removal of outdated geometry, respectively.

\paragraph{Baselines.}
We compare ReSegMap with six baselines: four online methods, including OnlineAnySeg \cite{tang2025onlineanyseg}, Stream3D \cite{xu2026stream3d}, ESAM-E (CA) \cite{xu2025embodiedsam}, and SAM3D-Online \cite{yang2023sam3d}, and two offline methods, SAM3D-Offline and OVIR-3D \cite{lu2023ovir}.

\paragraph{Implementation Details.}
We use frozen Mask2Former \cite{cheng2022masked} and LSeg \cite{li2022language} for 2D mask and visual feature extraction, respectively, and FCGF \cite{choy2019fully} for geometric feature extraction. We retain up to 16 historical segmentation keyframes, with a temporal decay factor of 0.95 and association/separation thresholds of $2/3$ and $1/3$. All experiments run on a single NVIDIA A100 GPU.

\subsection{Quantitative Results}
\label{sec:quantitative_results}

\begin{table*}[t]
    \centering
    \caption{\textbf{Quantitative comparison of 3D instance segmentation on static scenes.}
    The best, second-best, and third-best results are highlighted.}
    \label{tab:static_results}
    \setlength{\tabcolsep}{4pt}
    \renewcommand{\arraystretch}{1.12}
    \resizebox{\textwidth}{!}{
    \begin{tabular}{lcc|ccc|ccc|ccc}
        \toprule
        \multirow{2}{*}{Method}
        & \multirow{2}{*}{Online}
        & \multirow{2}{*}{Zero-shot}
        & \multicolumn{3}{c|}{ScanNet200}
        & \multicolumn{3}{c|}{SceneNN}
        & \multicolumn{3}{c}{Replica} \\
        \cmidrule(lr){4-6}
        \cmidrule(lr){7-9}
        \cmidrule(l){10-12}
        & &
        & $AP$ & $AP_{50}$ & $AP_{25}$
        & $AP$ & $AP_{50}$ & $AP_{25}$
        & $AP$ & $AP_{50}$ & $AP_{25}$ \\
        \midrule

        SAM3D-Offline
        & $\times$ & $\checkmark$
        & 11.62 & 30.55 & 55.46
        & 11.09 & 24.78 & \third{51.51}
        & 14.44 & 28.43 & 44.14 \\

        OVIR-3D
        & $\times$ & $\checkmark$
        & 7.54 & 21.33 & 47.82
        & 12.30 & 24.40 & 34.60
        & 8.06 & 19.24 & 35.63 \\

        \hdashline

        ESAM-E (CA)
        & $\checkmark$ & $\times$
        & 18.81 & \first{49.66} & \first{76.21}
        & 2.61 & 9.73 & 40.30
        & 8.06 & 22.10 & 41.42 \\

        OnlineAnySeg
        & $\checkmark$ & $\checkmark$
        & \second{21.30} & \third{40.63} & \third{60.68}
        & \second{18.10} & \second{35.30} & \first{59.50}
        & \third{17.29} & \third{31.52} & \third{45.35} \\

        SAM3D-Online
        & $\checkmark$ & $\checkmark$
        & 13.07 & 30.56 & 52.42
        & 9.10 & 21.30 & 43.40
        & 14.81 & 28.41 & 43.91 \\

        Stream3D
        & $\checkmark$ & $\checkmark$
        & \third{20.89} & 40.21 & 60.36
        & \third{14.01} & \third{27.84} & 45.73
        & \second{18.13} & \second{32.81} & \second{47.28} \\

        \midrule
        \textbf{Ours}
        & $\checkmark$ & $\checkmark$
        & \first{25.73} & \second{47.00} & \second{63.38}
        & \first{19.43} & \first{38.33} & \second{57.52}
        & \first{19.31} & \first{35.62} & \first{52.06} \\

        \bottomrule
    \end{tabular}
    }
\end{table*}

\paragraph{Results on Static Scenes.}
Table~\ref{tab:static_results} compares different methods on three static-scene datasets. ReSegMap achieves the highest AP on all three, reaching 25.73, 19.43, and 19.31 on ScanNet200, SceneNN, and Replica, respectively. It also achieves the best AP$_{50}$ on SceneNN and Replica and the best AP$_{25}$ on Replica. Although other methods perform better at certain IoU thresholds, ReSegMap consistently achieves the highest AP, demonstrating its effectiveness across diverse indoor scenes.

\paragraph{Results on Changing Scenes.}
Table~\ref{tab:dynamic_seg} reports instance segmentation results on changing scenes. ReSegMap ranks second across all three metrics on Flat, achieves the best AP and AP$_{50}$ on 3RScan, and obtains the highest AP on Aria. These results demonstrate its competitive segmentation performance under scene changes.

Table~\ref{tab:dynamic_correction} further evaluates geometry correction. ReSegMap achieves the highest RR on all three datasets (91.51\%, 91.71\%, and 95.66\%), while maintaining high PR (99.65\%, 98.10\%, and 96.00\%). In contrast, Stream3D and OVIR-3D exhibit nearly zero RR despite their high PR, indicating limited outdated geometry removal. These results highlight ReSegMap's ability to remove obsolete surfaces while preserving valid scene geometry.

\begin{table}[t]
    \centering
    \caption{\textbf{Quantitative comparison of 3D instance segmentation on changing scenes.}
    The best, second-best, and third-best results are highlighted.}
    \label{tab:dynamic_seg}
    \scriptsize
    \setlength{\tabcolsep}{1.5pt}
    \renewcommand{\arraystretch}{1.12}
    \resizebox{\columnwidth}{!}{
    \begin{tabular}{l|ccc|ccc|ccc}
        \toprule
        \multirow{2}{*}{Method}
        & \multicolumn{3}{c|}{Flat}
        & \multicolumn{3}{c|}{3RScan}
        & \multicolumn{3}{c}{Aria} \\
        \cmidrule(lr){2-4}
        \cmidrule(lr){5-7}
        \cmidrule(l){8-10}
        & $AP$ & $AP_{50}$ & $AP_{25}$
        & $AP$ & $AP_{50}$ & $AP_{25}$
        & $AP$ & $AP_{50}$ & $AP_{25}$ \\
        \midrule

        SAM3D-Offline
        & 15.47 & 21.39 & 24.73
        & 3.39 & 9.20 & 34.36
        & 2.17 & 6.91 & 14.87 \\

        OVIR-3D
        & \third{16.21} & \third{24.09} & 31.42
        & 2.45 & 7.06 & 24.24
        & 2.05 & 6.86 & \second{35.76} \\

        \hdashline

        ESAM-E (CA)
        & 6.47 & 15.29 & \third{33.43}
        & \third{5.13} & \second{16.07} & \first{45.04}
        & 0.74 & 2.68 & 13.14 \\

        OnlineAnySeg
        & 12.08 & 19.81 & 28.21
        & 2.69 & 6.34 & 14.58
        & \third{3.41} & \third{9.64} & 24.97 \\

        SAM3D-Online
        & 15.34 & 20.37 & 23.68
        & 3.35 & 9.29 & 37.37
        & 2.19 & 6.29 & 15.03 \\

        Stream3D
        & \first{21.55} & \first{33.11} & \first{41.94}
        & \second{5.92} & \third{13.92} & \third{37.75}
        & \second{7.62} & \first{21.53} & \first{36.63} \\

        \midrule
        \textbf{Ours}
        & \second{18.38} & \second{28.25} & \second{38.68}
        & \first{9.62} & \first{20.93} & \second{40.21}
        & \first{7.96} & \second{19.36} & \third{32.73} \\

        \bottomrule
    \end{tabular}
    }
\end{table}

\begin{table}[t]
    \centering
    \caption{\textbf{Quantitative comparison of scene geometry correction on changing scenes.}
    PR and RR measure geometry preservation and outdated geometry removal, respectively. Higher is better.}
    \label{tab:dynamic_correction}
    \scriptsize
    \setlength{\tabcolsep}{3pt}
    \renewcommand{\arraystretch}{1.12}
    \begin{tabular}{l|cc|cc|cc}
        \toprule
        \multirow{2}{*}{Method}
        & \multicolumn{2}{c|}{Flat}
        & \multicolumn{2}{c|}{3RScan}
        & \multicolumn{2}{c}{Aria} \\
        \cmidrule(lr){2-3}
        \cmidrule(lr){4-5}
        \cmidrule(l){6-7}
        & $PR$ & $RR$
        & $PR$ & $RR$
        & $PR$ & $RR$ \\
        \midrule

        SAM3D-Offline
        & 81.19 & \third{15.18}
        & 79.04 & \third{21.82}
        & 83.44 & \third{16.70} \\

        OVIR-3D
        & \first{99.94} & 0.07
        & \first{99.98} & 0.11
        & \first{99.89} & 0.08 \\

        \hdashline

        ESAM-E (CA)
        & \third{98.64} & 3.73
        & \third{95.39} & 5.24
        & \second{97.63} & 1.94 \\

        OnlineAnySeg
        & 76.94 & \second{36.05}
        & 92.82 & \second{36.37}
        & 80.65 & \second{19.46} \\

        SAM3D-Online
        & 81.13 & 15.15
        & 78.41 & 21.05
        & 83.45 & 16.65 \\

        Stream3D
        & \first{99.94} & 0.07
        & \first{99.98} & 0.11
        & \first{99.89} & 0.08 \\

        \midrule
        \textbf{Ours}
        & \second{99.65} & \first{91.51}
        & \second{98.10} & \first{91.71}
        & \third{96.00} & \first{95.66} \\

        \bottomrule
    \end{tabular}
\end{table}

\begin{figure*}[t]
    \centering
    \includegraphics[width=0.6\textwidth]{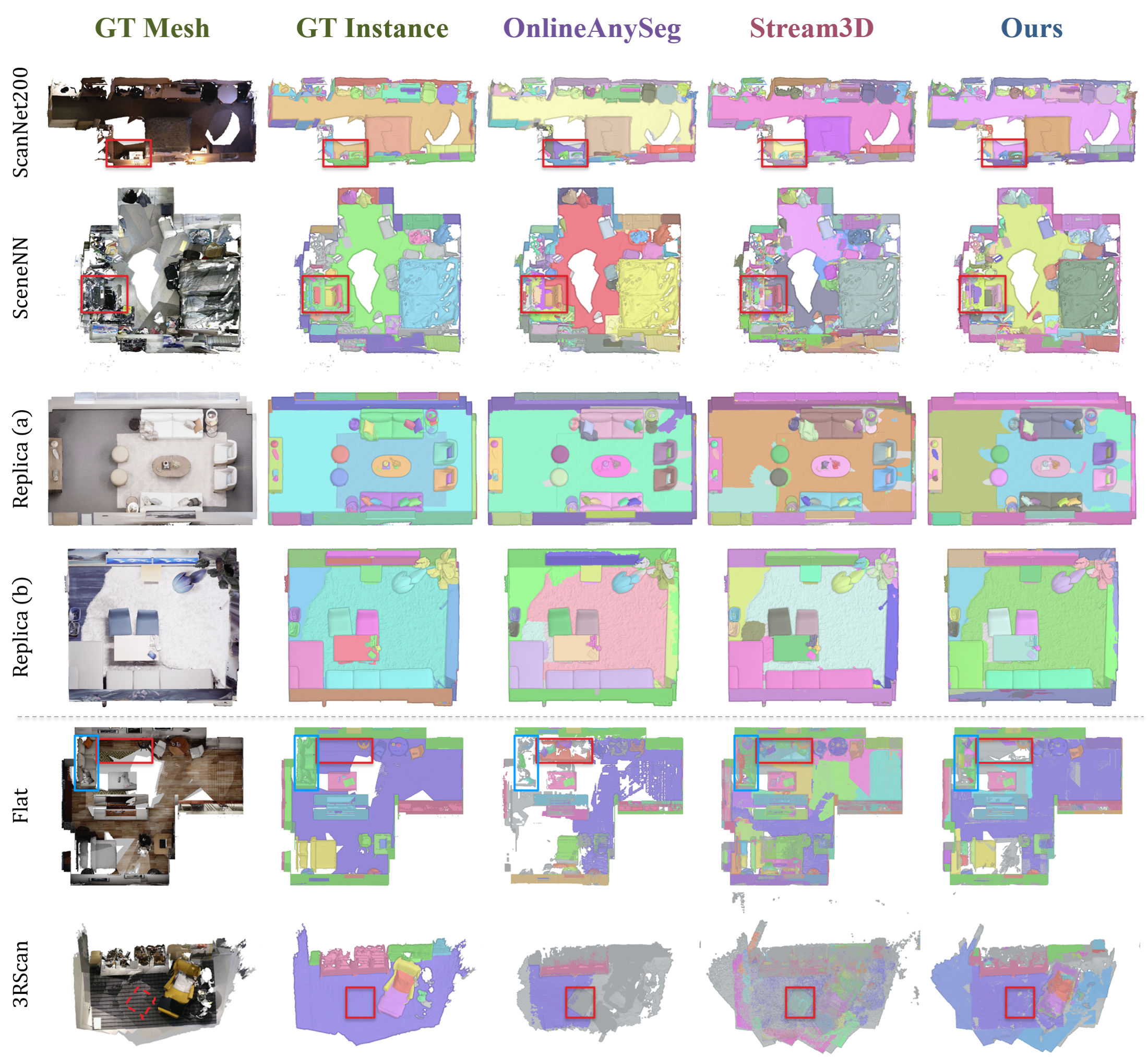}
    \caption{\textbf{Qualitative comparisons on static and changing scenes.}
    From left to right: ground-truth mesh, ground-truth instances,
    OnlineAnySeg, Stream3D, and ReSegMap.
    The first four rows show static scenes, while the last two
    rows show changing scenes. Colored boxes highlight regions
    of interest. In the Flat example, the red and blue boxes
    indicate the sofa's positions before and after relocation,
    respectively. In the 3RScan example, the dashed outline
    marks the original location of a removed coffee table.}
    \label{fig:qualitative}
\end{figure*}

\subsection{Qualitative Results}
\label{sec:qualitative_results}

\paragraph{Static Scenes.}
The first four rows of Fig.~\ref{fig:qualitative} show comparisons on static scenes. ReSegMap produces more coherent instance segmentation results, better preserving object boundaries and distinguishing adjacent instances, with fewer erroneous merges and fragmented assignments.

\paragraph{Changing Scenes.}
The last two rows illustrate scene adaptation. In Flat, ReSegMap removes outdated geometry at the sofa's original location and updates its new position. In 3RScan, it removes the outdated geometry at the former location of the removed coffee table. These results demonstrate its ability to maintain up-to-date instance maps under object motion and removal.

\subsection{Ablation Study}
\label{sec:ablation}

\paragraph{Overall Module Ablation.}
Table~\ref{tab:module_ablation} evaluates the contributions of different modules on SceneNN. Removing ordinary merging (A0), temporal supplementary merging (A1), or inter-region correction (A2) reduces AP from 19.43 to 16.62, 16.32, and 14.51, respectively. Inter-region correction has the largest impact, with a 4.93-point AP drop. Moreover, adding temporal supplementary merging to ordinary merging alone (B1 vs. B0) does not improve performance, highlighting the importance of combining supplementary association with subsequent correction.

\paragraph{Temporal Design Ablation.}
Table~\ref{tab:temporal_ablation} evaluates temporal correction on ScanNet200. Removing historical keyframe revisiting reduces AP from 25.73 to 21.55, while replacing confidence-weighted minimum cut with ID-ordered greedy regrouping reduces it to 23.20. These results demonstrate the importance of historical evidence and confidence-aware graph optimization for correcting instance associations. Here, \texttt{no\_history} disables historical keyframe revisiting, while \texttt{index\_greedy} replaces minimum-cut regrouping with ID-ordered greedy regrouping.

\begin{table}[t]
    \centering
    \caption{\textbf{Overall module ablation on SceneNN (12 scenes).}
    OM: ordinary merging; TSM: temporal supplementary merging;
    IRC: inter-region correction; IRP: intra-region partition.}
    \label{tab:module_ablation}
    \scriptsize
    \setlength{\tabcolsep}{3pt}
    \renewcommand{\arraystretch}{1.12}
    \begin{tabular}{lc|ccc}
        \toprule
        Variant & Configuration
        & $AP$ & $AP_{50}$ & $AP_{25}$ \\
        \midrule

        B0 & OM
        & 16.68 & 32.78 & 53.57 \\

        B1 & OM+TSM
        & 12.71 & 22.82 & 36.41 \\

        \hdashline

        A0 & TSM+IRC+IRP
        & 16.62 & 32.10 & 52.17 \\

        A1 & OM+IRC+IRP
        & 16.32 & 32.54 & 55.36 \\

        A2 & OM+TSM+IRP
        & 14.51 & 26.65 & 43.03 \\

        \midrule
        \textbf{A3} & \textbf{Full}
        & \first{19.43} & \first{38.33} & \first{57.52} \\

        \bottomrule
    \end{tabular}
\end{table}

\begin{table}[t]
    \centering
    \caption{\textbf{Temporal correction ablation on ScanNet200 (10 scenes).}}
    \label{tab:temporal_ablation}
    \scriptsize
    \setlength{\tabcolsep}{5pt}
    \renewcommand{\arraystretch}{1.15}
    \begin{tabular}{l|ccc}
        \toprule
        Variant & $AP$ & $AP_{50}$ & $AP_{25}$ \\
        \midrule

        \textbf{Full}
        & \first{25.73} & \first{47.01} & \first{63.38} \\

        \texttt{no\_history}
        & 21.55 & 42.97 & 57.92 \\

        \texttt{index\_greedy}
        & 23.20 & 45.76 & 60.64 \\

        \bottomrule
    \end{tabular}
\end{table}

\section{Conclusion}
We presented ReSegMap, an online zero-shot 3D instance segmentation framework that continually corrects instance structures and scene geometry from incoming RGB-D observations. It combines editable surfel-based regions, geometry-guided merging, and multi-observation temporal correction to refine instance assignments, while depth-based change verification removes outdated geometry. Experiments on static and changing-scene datasets demonstrate its effectiveness in maintaining up-to-date instance maps.

{
    \small
    \bibliographystyle{resegmap_fullname}
    \bibliography{main}
}

\end{document}